\documentclass[a4paper,twoside]{article}

\usepackage{epsfig}
\usepackage{subcaption}
\usepackage{calc}
\usepackage{amssymb}
\usepackage{amstext}
\usepackage{amsmath}
\usepackage{amsthm}
\usepackage{multicol}
\usepackage{pslatex}
\usepackage{apalike}
\usepackage{algorithm2e}
\usepackage[bottom]{footmisc}

\usepackage{graphicx}
\usepackage{amsmath, amssymb, bm}
\usepackage{blkarray, bigstrut} 
\usepackage{xcolor}
\usepackage{transparent}
\usepackage{booktabs}
\usepackage{hyperref} 
\usepackage{amsthm}
\usepackage{booktabs}
\newtheorem{theorem}{Theorem}
\newtheorem{lemma}{Lemma}

\theoremstyle{definition}

\theoremstyle{plain}

\usepackage{SCITEPRESS}     

\begin{document}

\title{Edge-Aware Constrained Graph Hamiltonian Networks for Chaotic Dynamics Prediction}

\author{\authorname{Ruibiao Zhu\sup{1}\orcidAuthor{0009-0005-0425-9823}, Claire Yang\sup{2}\orcidAuthor{0009-0001-0054-9453}, Sai Ma\sup{1}\orcidAuthor{0009-0003-1608-9660} and Sichao Li\sup{3}\orcidAuthor{0000-0002-0097-6754}}
\affiliation{\sup{1}School of Computing, College of Systems and Society, Australian National University, Canberra, Australia} 
\affiliation{\sup{2}Sagacis Labs, Canberra, Australia} 
\affiliation{\sup{3}School of Computer Science, University of Sydney, Sydney, Australia}
\email{ruibiao.zhu@anu.edu.au, claireyang@sagacislabs.org, sai.ma@anu.edu.au, sichao.li@sydney.edu.au}
}


\abstract{Accurate prediction of chaotic mechanical systems is central to scientific simulation, yet remains difficult because small state errors amplify rapidly, interactions are structured and state-dependent, and generic neural predictors often violate energy consistency. We propose \emph{Edge-Aware Constrained Graph Hamiltonian Networks (ECGHN)}, a Hamiltonian graph-learning framework that represents physical components as nodes and models pairwise couplings through directed, edge-aware message passing. ECGHN encodes relative displacements for the gravitational three-body problem and angular differences for a real experimental double pendulum, aggregates interactions with sender and receiver incidence matrices, and adds an explicit energy-loss term to regularize the learned dynamics. We evaluate ECGHN on Runge-Kutta (RK4) generated three-body trajectories and real double-pendulum measurements against Hamiltonian Neural Networks (HNN), Hamiltonian Graph Networks (HGN), and HNN-Transformer baselines using different evaluation metrics. The results show that ECGHN improves position prediction and substantially reduces energy error on both chaotic tasks. Ablations further analyze the effect of conservation regularization strength and activation choice. These findings indicate that edge-aware Hamiltonian message passing can improve chaotic dynamics prediction and motivate future work on stronger conservation guarantees and structure-preserving extensions.}

\onecolumn \maketitle \normalsize \setcounter{footnote}{0} \vfill

\section{INTRODUCTION} 

Hamiltonian mechanics provides a principled framework for modeling a broad class of conservative dynamical systems by representing their evolution through a scalar energy function, the Hamiltonian $\mathcal{H}(\bm{p},\bm{q})$, defined on generalized coordinates $\bm{p}$ and canonical momenta $\bm{q}$ \cite{reichl2016modern}. The associated Hamilton's equations yield a first-order vector field whose trajectories preserve the symplectic structure of phase space and, for time-invariant Hamiltonians, conserve total energy \cite{chow2024classical}. These properties make Hamiltonian formulations especially valuable for simulation of chaotic phenomena.\footnote{Accepted in ICPRAM 2027 (the 16th International Conference on Pattern Recognition Applications and Methods)}

Specifying an accurate Hamiltonian for complex systems is often challenging because of unknown forces, unmodeled couplings, noisy measurements, and parameter uncertainty. To address this, a growing body of \emph{Hamiltonian learning} methods introduces physics-inspired inductive biases into neural networks so that the learned dynamics better respect invariants such as energy conservation and symplectic structure. A representative line of work is Hamiltonian Neural Networks (HNNs) \cite{greydanus2019hamiltonian}, which learn a scalar Hamiltonian $\mathcal{H}_\theta(\bm{p},\bm{q})$ and recover the vector field by differentiating $\mathcal{H}_\theta$ according to Hamilton's equations, yielding rollouts that are typically more stable and physically consistent than unconstrained black-box predictors \cite{li2026chain,yuan2026sivia}.

Recent related work has also explored learning Hamiltonians with architectures that better capture interactions and long-range dependencies. Hamiltonian Graph Networks (HGNs) \cite{sanchez2019hamiltonian} incorporate message passing to parameterize $\mathcal{H}_\theta$ with an explicit relational inductive bias, allowing the learned energy function to reflect structured couplings in multi-body systems. More recently, Transformer-based variants \cite{jang2026transformer,HNN_transformer2023} have been investigated to learn $\mathcal{H}_\theta$ with attention mechanisms that can model global context and complex interaction patterns across many components.

In this work, we propose \emph{Edge-Aware Constrained Graph Hamiltonian Networks (ECGHN)}, which integrate Hamiltonian structure with graph-based relational modeling to learn dynamics in chaotic systems. We evaluate ECGHN on two challenging benchmarks: (i) the gravitational three-body problem, a canonical chaotic multi-body system, and (ii) a double pendulum dataset collected from real experiments. Across both systems, our results show that ECGHN yields more accurate predictions than prior Hamiltonian-learning baselines, including HNNs, HGNs, and HNN-Transformers, while also producing substantially lower energy error on two chaotic tasks (Table~\ref{tab_three_body_result} and Table~\ref{tab_double_pen_result}).

\section{METHODS}
\subsection{Hamiltonian mechanics}

Following Hamiltonian Neural Networks (HNNs) \cite{greydanus2019hamiltonian}, we represent the system state with $(\bm{p},\bm{q})$, where $\bm{p}$ denotes generalized coordinates and $\bm{q}$ denotes canonical momenta. Hamiltonian mechanics defines a scalar energy function $\mathcal{H}(\bm{p},\bm{q})$ whose partial derivatives specify the dynamics via Hamilton's equations:
\begin{equation}
\label{eq:Hamilton}
    \dot{\bm{p}} = \frac{d\bm{p}}{dt}=\frac{\partial \mathcal{H}}{\partial \bm{q}},\qquad
    \dot{\bm{q}} = \frac{d\bm{q}}{dt}=-\frac{\partial \mathcal{H}}{\partial \bm{p}}.
\end{equation}

As shown in Eq.~\ref{eq:Hamilton}, moving the state $(\bm{p},\bm{q})$ in the Hamiltonian vector-field direction $(\partial \mathcal{H}/\partial \bm{q},-\partial \mathcal{H}/\partial \bm{p})$ gives the time evolution of the system. HNNs, HGNs, and HNN-Transformers therefore parameterize $\mathcal{H}$ with a neural network $\mathcal{H}_\theta(\bm{p},\bm{q})$ and obtain this vector field by automatic differentiation of $\mathcal{H}_\theta$ \cite{greydanus2019hamiltonian}.

\subsection{Datasets}

\subsubsection{Three-body problem} We generate 100,000 near-circular, gravitational three-body trajectories using the same procedure as in Hamiltonian Neural Networks \cite{greydanus2019hamiltonian}: the system's ordinary differential equations are numerically integrated with a fourth-order Runge--Kutta (RK4) solver to obtain ground-truth rollouts \cite{dormand1980family,runge1895numerische}. Let $\bm{p}_i\in\mathbb{R}^d$ and $\bm{q}_i\in\mathbb{R}^d$ denote the position and momentum of body $i$, respectively, with mass $m_i$ and gravitational constant $G$. The Newtonian three-body Hamiltonian \cite{lousto2008three} is
\begin{equation}
\label{eq:three_body_hamiltonian}
    \mathcal{H}_{\mathrm{3\text{-}body}}(\bm{p},\bm{q})=
    \sum_{i=1}^{3}\frac{|\bm{q}_i|^2}{2m_i}
    -G\sum_{1\leq i<j\leq 3}\frac{m_i m_j}{|\bm{p}_i-\bm{p}_j|}.
\end{equation}

\subsubsection{Double pendulum problem} We use the double pendulum dataset collected from real experiments \cite{schmidt2009distilling}. In that work, the double pendulum is reported as the most complex chaotic system among their experimental case studies. For a planar double pendulum, let $\bm{p}=(p_1,p_2)$ be the angular coordinates, $\bm{q}=(q_1,q_2)$ be their conjugate momenta, $m_1,m_2$ be the masses, $l_1,l_2$ be the rod lengths, $g$ be gravitational acceleration, $\Delta=p_1-p_2$, and $D=m_1+m_2\sin^2\Delta$. The canonical Hamiltonian form used for Hamiltonian dynamics of the double pendulum \cite{schmidt2009distilling,udwadia2016constrained} is
\begin{equation}
\label{eq:double_pendulum_hamiltonian}
\begin{split}
    \mathcal{H}_{\mathrm{dp}}(\bm{p},\bm{q})
    &= \frac{q_1^2}{2l_1^2D}
       + \frac{(m_1+m_2)q_2^2}{2m_2l_2^2D} \\
    &{}- \frac{q_1q_2\cos\Delta}{l_1l_2D} \\
    &{}- (m_1+m_2)gl_1\cos p_1 - m_2gl_2\cos p_2.
\end{split}
\end{equation}

\subsection{Model framework}
\label{sec:model_framework}
\begin{figure*}[t]
\centering
\includegraphics[width=1\textwidth]{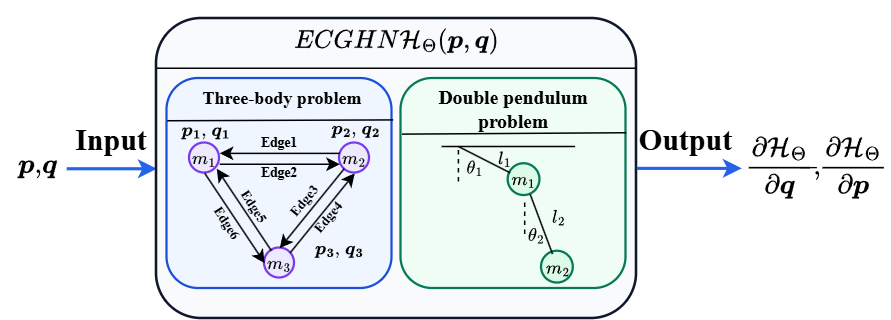}
\caption{Model flowchart of the proposed ECGHN framework. The left inner panel illustrates graph construction for the three-body problem: each celestial body is represented as a node, node features store object-level physical quantities, and directed edge features encode relative displacement. The right inner panel illustrates graph construction for the double pendulum problem: each pendulum component is represented as a node, node features store object-level physical quantities, and directed edge features encode relative angle difference and displacement. }

\label{fig:model_flowchart}
\end{figure*}

The proposed Edge-Aware Constrained Graph Hamiltonian Networks (ECGHN) parameterizes the Hamiltonian vector field with the following message-passing computation:

\begin{equation} \label{ECGHN}
\mathcal{H}_\Theta(\bm{p},\bm{q}) =\gamma_{_{\theta_2}}(\bm{X};R_r\phi_{\theta_1}(R_r^T\bm{X}; R_s^T\bm{X}; E)),
\end{equation}

where $\bm{X}=[\bm{x}_1;\ldots;\bm{x}_n]$ is the node-feature matrix for the current physical state. Figure~\ref{fig:model_flowchart} summarizes the ECGHN model flowchart and shows the graph construction used for the three-body problem in its left panel. In the three-body system, each celestial body is treated as a node; in the double pendulum setting, each pendulum component is represented as a node. Each node feature $\bm{x}_i$ stores information local to one physical component, such as mass, translational velocity $v_i$ for particles or angular velocity $\omega_i$ for pendulum, and geometric parameters such as radius $r_i$ or rod length $l_i$ when available. Thus, node features describe individual objects, while edge features describe pairwise relations between objects.

When constructing states into the directed graph with $n$ nodes and $m$ directed edges, let the $j$th edge be written as $\bm{e}_j=(s_j,r_j) \in\mathbb R^{d_e},\qquad j=1,\dots,m,$ where $s_j\in\{1,\dots,n\}$ is the sender node and $r_j\in\{1,\dots,n\}$ is the receiver node. For the edge-feature vector $\bm{e}_j$ encodes the relative configuration of the receiver with respect to the sender. In the three-body system, $\bm{e}_j$ is the relative displacement between two bodies; in the pendulum setting, $\bm{e}_j$ is the angular difference between connected components. The edge-feature matrix used in Eq.~\ref{ECGHN} is the row-wise stack of these edge-feature vectors:
\begin{equation}
\label{eq:edge_feature_matrix}
    E=[\bm{e}_1;\bm{e}_2;\ldots;\bm{e}_m]\in\mathbb R^{m\times d_e},
\end{equation}
where the $j$th row of $E$ is the feature vector $\bm{e}_j$ associated with directed edge $j$. We construct two binary incidence matrices, $R_s,R_r\in\{0,1\}^{n\times m}$, to identify the sender and receiver of each directed edge:
\begin{equation}
\label{eq:relation_matrices_main}
\begin{aligned}
    (R_s)_{ij}&=\begin{cases}1, & i=s_j,\\0, & i\neq s_j,\end{cases}
    &
    (R_r)_{ij}&=\begin{cases}1, & i=r_j,\\0, & i\neq r_j.\end{cases}
\end{aligned}
\end{equation}
Thus $(R_s^{\top}\bm{X})_j=\bm{x}_{s_j}$ and $(R_r^{\top}\bm{X})_j=\bm{x}_{r_j}$ gather sender and receiver node features for edge $j$. This makes Eq.~\ref{ECGHN} fully specified from the node features, edge attributes, and incidence matrices.

We implement the GNN message-passing functions using multi-layer perceptrons (MLPs) \cite{messagepassing1990}. Specifically, the edge function $\phi_{\theta_1}$ (with learnable parameters $\theta_1$) and the node update function $\gamma_{\theta_2}$ (with learnable parameters $\theta_2$) are instantiated as MLPs with four hidden layers of width 150 and one hidden layer of width 100, respectively. The products $R_s^T\bm{X}$ and $R_r^T\bm{X}$ gather the sender and receiver node features for all directed edges. The edge network $\phi_{\theta_1}$ then computes an interaction message from the concatenated sender features, receiver features, and edge feature $E$. Multiplication by $R_r$ sums incoming edge messages at each receiver node, and $\gamma_{\theta_2}$ combines each node's current feature vector with this aggregated interaction information to predict the Hamiltonian \cite{Zhu2026SeaIceFloe}. 

For nonlinearities, we use the SiLU activation throughout \cite{elfwing2018sigmoid} rather than ReLU \cite{ReLU2000}. SiLU is smooth and non-monotonic, which can improve expressiveness and mitigate the near-zero gradient behavior that can arise in saturated regimes of sigmoid-like activations, leading to more effective optimization in practice.

\subsubsection{Evaluation metrics}
\label{sec:evaluation_metrics}
At rollout step $t$, let $(\hat{\bm{p}}_t,\hat{\bm{q}}_t)$ and $(\bm{p}_t,\bm{q}_t)$ denote the predicted and ground-truth phase-space states, respectively. $\bm{p}$ denotes generalized coordinates and $\bm{q}$ denotes canonical momenta. 
Let the task-specific reference Hamiltonian be
\[
    \mathcal{H}_{\star}(\bm{p},\bm{q})=\begin{cases}
        \mathcal{H}_{\mathrm{3\text{-}body}}(\bm{p},\bm{q}), & \text{three-body task},\\
        \mathcal{H}_{\mathrm{dp}}(\bm{p},\bm{q}), & \text{double-pendulum task}.
    \end{cases}
\]
We compute the predicted and reference energy sequences as
\[
    \hat{\mathcal{E}}_t=\mathcal{H}_{\Theta}(\bm{p}_t,\bm{q}_t),
    \qquad
    \mathcal{E}_t^{\star}=\mathcal{H}_{\star}(\bm{p}_t,\bm{q}_t).
\]
The coordinate and energy errors are
\begin{equation}
\label{eq:main_mse_metrics}
\begin{aligned}
    \mathrm{Coord.\ MSE} &= \frac{1}{T}\sum_{t=1}^{T}(\hat{\bm{p}}_t-\bm{p}_t)^2,\\
    \mathrm{Energy\ MSE} &= \frac{1}{T}\sum_{t=1}^{T}(\hat{\mathcal{E}}_t-\mathcal{E}_t^{\star})^2.
\end{aligned}
\end{equation}
We also report the Pearson correlation coefficient (PCC) between the vectorized predicted and ground-truth coordinate trajectories:
\begin{equation}
\label{eq:main_pcc}
    \mathrm{PCC}=
    \frac{\sum_{t=1}^{T}(\hat{\bm{p}}_t-\overline{\hat{\bm{p}}_t})(\bm{p}_i-\overline {\bm{p}_i})}{
    \sqrt{\sum_{t=1}^{T}(\hat{\bm{p}}_t-\overline{\hat{\bm{p}}_t})^2}
    \sqrt{\sum_{t=1}^{T}(\bm{p}_i-\overline {\bm{p}_i})^2}}.
\end{equation}
Lower MSE values indicate better coordinate or energy agreement, while PCC values closer to $1$ indicate stronger coordinate-trajectory agreement.

\subsubsection{Loss functions}
Let $\mathcal{H}_\Theta(\bm{p},\bm{q})$ denote the learned Hamiltonian and let $\lambda_E\geq 0$ denote the energy-regularization weight. Following the HNN loss form, the dynamics loss is
\begin{equation} \label{eq:loss}
\begin{aligned}
\mathcal{L}_{\mathrm{dyn}}
&=\left\|\frac{\partial \mathcal{H}_\Theta}{\partial \bm{q}}
-\frac{\partial \bm{p}}{\partial t}\right\|_2
+\left\|\frac{\partial \mathcal{H}_\Theta}{\partial \bm{p}}
+\frac{\partial \bm{q}}{\partial t}\right\|_2,\\
\mathcal{L}_{E}^{\mathrm{3\text{-}body}}
&=\left\|\mathcal{H}_\Theta(\bm{p},\bm{q})
-\mathcal{H}_{\mathrm{3\text{-}body}}(\bm{p},\bm{q})\right\|_2,\\
\mathcal{L}_{E}^{\mathrm{dp}}
&=\left\|\mathcal{H}_\Theta(\bm{p},\bm{q})
-\mathcal{H}_{\mathrm{dp}}(\bm{p},\bm{q})\right\|_2.
\end{aligned}
\end{equation}

The training objective matches the Hamiltonian gradients to the ground-truth time derivatives computed from $(\bm{p},\bm{q})$. For the energy-regularized variant, we use
\begin{equation}
\label{eq:total_loss}
\begin{aligned}
    \mathcal{L}&=\mathcal{L}_{\mathrm{dyn}}+\lambda_E\mathcal{L}_{E},\\
    \qquad
    \mathcal{L}_{E}&=\begin{cases}
        \mathcal{L}_{E}^{\mathrm{3\text{-}body}}, & \text{three-body task},\\
        \mathcal{L}_{E}^{\mathrm{dp}}, & \text{double-pendulum task}.
    \end{cases}
\end{aligned}
\end{equation}

\subsubsection{Training}
All models are trained on paired ground-truth and predicted samples using an 80\%/20\% train/test split. We use the Adam optimizer \cite{kingma2014adam} with a batch size of 200. We set the initial learning rate to $1\times10^{-4}$ and apply an exponential decay schedule with a multiplicative factor of 0.99 per epoch. This schedule reflects the strong sensitivity of neural training to the learning rate: larger steps early in training encourage exploration of the loss landscape, while progressively smaller steps later support stable convergence. Prior theoretical and empirical studies also suggest that decaying the learning rate can act as an implicit regularizer by reducing premature memorization of spurious patterns and improving generalization \cite{d2024we,gong2026multimodal,li2026multimodal,yuan2026fermatsyn,yuan2026medrag}.

\section{RESULTS} 
\label{sec:results}

\begin{table*}
\centering
\caption{Model performance comparison in the three-body problem. HNN denotes Hamiltonian Neural Networks, HGN denotes Hamiltonian Graph Networks, and EL denotes the added energy-loss regularizer.}\label{tab_three_body_result}

\begin{tabular}{@{}lccc@{}}
\toprule
{Model} & {Coord. MSE}  & {Energy MSE}  & {PCC}\\ 
\midrule 
\text{HNN\cite{greydanus2019hamiltonian}} & $0.38856\pm0.39$ & $2.61620\pm1.44$ & 0.89824\\
\text{HGN\cite{sanchez2019hamiltonian}} & $0.11270\pm0.12$ & $1.07327\pm0.65$ & 0.97148\\  
\text{HNN-Transformer\cite{HNN_transformer2023}} & $0.2983\pm0.30$ &$0.90807\pm0.62$ &0.91362\\
\text{ECGHN} & $\textbf{0.09231}\pm0.14$ & $0.20590 \pm 0.13$ &\textbf{0.97324}\\
\text{ECGHN+EL (ReLU)}  & $0.10968\pm0.13$ & $0.18746 \pm 0.12$ & 0.96803\\
\text{ECGHN+EL} & $0.10579\pm0.16$ & $\textbf{0.16256} \pm 0.11$ & 0.96921\\
\bottomrule
\end{tabular}

\end{table*}

\begin{table*}
\centering
\caption{Model performance comparison in the double pendulum problem.}\label{tab_double_pen_result}

\begin{tabular}{@{}lccc@{}}
\toprule
{Model} & {Coord. MSE}  & {Energy MSE}  & {PCC}\\ 
\midrule 
\text{HNN\cite{greydanus2019hamiltonian}} & $0.4435\pm0.029$ & $5.6738\pm0.324$ &0.9317\\
\text{HGN\cite{sanchez2019hamiltonian}} & $0.4365\pm0.046$ & $2.6704\pm0.220$ &0.9130\\  
\text{HNN-Transformer\cite{HNN_transformer2023}} & $2.8460\pm0.211$ &$ 26.4496\pm1.222$ &0.0422\\
\text{ECGHN} & $0.0586\pm0.006 $ & $0.6284 \pm 0.049$ &0.9888\\
\text{ECGHN+EL (ReLU)}  & $0.0449\pm0.004$ & $0.6137 \pm 0.031$ & 0.9915\\
\text{ECGHN+EL} & $\textbf{0.0227}\pm0.003$ & $\textbf{0.5432} \pm 0.034$ & \textbf{0.9957}\\
\bottomrule
\end{tabular}

\end{table*}
Tables~\ref{tab_three_body_result} and~\ref{tab_double_pen_result} summarize predictive accuracy (Coord. MSE), physical consistency (Energy MSE), and trajectory agreement (PCC), using the metric definitions in Section~\ref{sec:evaluation_metrics}. For the energy-loss (EL) variants, we sweep the regularization weight $\lambda_E$ over the interval $[0,2]$ and report the representative setting $\lambda_E=1$ in both tables. In the three-body problem, ECGHN achieves the lowest coordinate error ($0.09231$) and the highest PCC ($0.97324$), while ECGHN+EL obtains the smallest Energy MSE ($0.16256$). In the double pendulum experiments, ECGHN+EL is best across all three metrics (Coord. MSE $0.0227$, Energy MSE $0.5432$, PCC $0.9957$), indicating that the proposed model family improves both state accuracy and conservation of energy on a real-world chaotic system. Comparing baselines, HGN substantially improves over HNN in the three-body task (Coord. MSE $0.11270$ vs.\ $0.38856$, PCC $0.97148$ vs.\ $0.89824$), consistent with the advantage of adding relational inductive bias via graph message passing for multi-body interactions \cite{sanchez2019hamiltonian}.

The HNN-Transformer baseline performs poorly in our setting, especially on the double pendulum where it exhibits very large coordinate and energy errors (Coordinates MSE $2.8460$, Energy MSE $26.4496$) and near-zero correlation (PCC $0.0422$). One plausible explanation is over-smoothing, and the main argument is self-contained as follows. For one unmasked self-attention head with input features $H\in\mathbb R^{n\times d}$, define $Q=HW_Q$, $K=HW_K$, and $V=HW_V$. The update for receiver component $i$ is
\begin{equation}
\label{eq:main_attention_graph}
    \bm{z}_i=\sum_{j=1}^{n}\alpha_{ij}\bm{v}_j,
    \qquad
    \alpha_{ij}=\frac{\exp(\bm{q}_i^{\top}\bm{k}_j/\sqrt{d_k})}
    {\sum_{r=1}^{n}\exp(\bm{q}_i^{\top}\bm{k}_r/\sqrt{d_k})}.
\end{equation}
For finite query--key scores and no mask, $\alpha_{ij}>0$ for every ordered pair $(j,i)$, so each component receives a weighted message from every component, including itself. Thus unmasked self-attention has the edge support of a complete directed graph with self-loops \cite{dwivedi2021generalization,hussain2022global,Yangmask2026,wang2026Hull}.

This dense mixing can erase component-specific information when repeated. In the standard linearized GCN model, let $\widehat A=A+I_n$, $\widehat D_{ii}=\sum_j\widehat A_{ij}$, and $S=\widehat D^{-1/2}\widehat A\widehat D^{-1/2}$. For any connected graph with self-loops and scalar or vector node features $Y$, repeated propagation satisfies
\begin{equation}
\label{eq:main_oversmoothing_limit}
    \lim_{L\to\infty}S^L Y=\bm{v}\bm{v}^{\top}Y,
    \qquad
    \bm{v}=\frac{\widehat D^{1/2}\mathbf 1}{\|\widehat D^{1/2}\mathbf 1\|_2}.
\end{equation}
The limit lies in a one-dimensional stationary subspace, so initially distinct node features become aligned with the same degree-weighted pattern. A detailed proof and supplementary materials are provided in the online appendix\footnote{Online appendix: \url{https://github.com/zhuruibiao/appendix/blob/main/Appendix.pdf}.}. This mechanism is consistent with theoretical results showing that deep GNNs can lose node-distinguishing information exponentially and that attention-based GNNs, including graph transformers, do not in general avoid over-smoothing \cite{oono2020graph,wu2023demystifying}. It is also consistent with analyses of pure self-attention showing a bias toward token uniformity and rank-one degeneration in depth without skip connections or MLPs \cite{dong2021attention}. Although residual connections and feed-forward blocks in practical Transformer variants can reduce this degeneration, our results suggest that dense global mixing in the HNN-Transformer may still blur local phase-space distinctions that are important for chaotic dynamics, where small local errors can rapidly amplify and degrade long-horizon rollouts. Table~\ref{tab:working_example_theorem} provides a concrete linearized propagation example: as the layer depth $L$ increases, the distance to the stationary feature pattern drops from $0.364592$ at $L=0$ to approximately zero by $L=50$, illustrating how repeated message passing can erase node-distinguishing information. This supports over-smoothing as a plausible explanation for the poor HNN-Transformer performance on the double pendulum task, rather than a direct causal measurement of the trained Transformer baseline.

\begin{table*}
\centering
\small
\caption{Linearized message-passing example illustrating the over-smoothing mechanism used to interpret the poor HNN-Transformer performance in the double pendulum task. The iterates $\bm{h}^{(L)}=S^L\bm{x}$ converge to $\bm{h}^{\star}$, a scalar multiple of the eigenvector $\bm{v}$ associated with eigenvalue $1$, showing how repeated propagation can drive initially distinct node features toward a low-dimensional stationary pattern.}
\begin{tabular}{rrrrrrc}
\toprule
$L$ & $h_1^{(L)}$ & $h_2^{(L)}$ & $h_3^{(L)}$ & $h_4^{(L)}$ & $h_5^{(L)}$ & $\|\bm{h}^{(L)}-\bm{h}^{\star}\|_2$\\
\midrule
0  & 0.100000 & 0.300000 & 0.200000 & 0.000000 & 0.400000 & 0.364592\\
1  & 0.161603 & 0.186603 & 0.161603 & 0.216421 & 0.200000 & 0.082563\\
2  & 0.188774 & 0.155502 & 0.188774 & 0.205617 & 0.176517 & 0.042614\\
3  & 0.190681 & 0.160823 & 0.190681 & 0.208199 & 0.160955 & 0.027624\\
5  & 0.195237 & 0.166465 & 0.195237 & 0.202460 & 0.149273 & 0.012074\\
10 & 0.197890 & 0.171038 & 0.197890 & 0.198798 & 0.141351 & 0.001532\\
20 & 0.198265 & 0.171697 & 0.198265 & 0.198279 & 0.140217 & 0.000025\\
50 & 0.198271 & 0.171707 & 0.198271 & 0.198271 & 0.140199 & 0.000000\\
\bottomrule
\end{tabular}

\label{tab:working_example_theorem}
\end{table*}

Across these benchmarks, ECGHN variants outperform prior Hamiltonian-learning baselines, supporting the design choice of explicitly incorporating richer edge information for interaction modeling. In contrast to HGNs that predict per-node effects without fully leveraging edge features, ECGHN uses edge attributes to better parameterize couplings, which can improve both coordinate prediction and energy consistency in interacting systems \cite{sanchez2019hamiltonian}. The $\lambda_E$ sweep further shows an accuracy--conservation trade-off: increasing the energy-loss weight reduces Energy MSE, but overly large weights close to $2$ can increase Coord. MSE because the training objective emphasizes energy matching at the expense of pointwise state accuracy. This behavior is consistent with the known sensitivity of composite physics-informed losses to the relative weighting of their terms \cite{wang2021understanding}. We therefore use $\lambda_E=1$ for the ECGHN+EL results reported in Tables~\ref{tab_three_body_result} and~\ref{tab_double_pen_result}, which provides a stable balance between coordinate prediction and energy consistency across the two tasks.

Finally, the activation study shows that using a smooth, non-monotonic activation (SiLU) can yield better performance than ReLU in these dynamics models. This is consistent with prior empirical findings that SiLU often outperforms ReLU in deeper networks by providing smoother gradients and improved optimization behavior \cite{elfwing2018sigmoid,hendrycks2016gaussian,ramachandran2017swish}. In our experiments, replacing SiLU with ReLU in the energy-regularized ECGHN slightly worsens the three-body metrics and more noticeably degrades the double pendulum results, reinforcing that optimization details (including activation functions) interact with physics-based inductive biases and can slightly affect both accuracy and conservation.

\section{CONCLUSIONS}

This paper introduces \emph{Edge-Aware Constrained Graph Hamiltonian Networks (ECGHN)} for learning chaotic dynamics by combining Hamiltonian structure with explicit relational inductive biases via graph message passing. Across both the gravitational three-body problem and a real-world double pendulum dataset, ECGHN achieves lower trajectory error and improved energy consistency compared with prior Hamiltonian-learning baselines such as HNNs and HGNs, indicating that enriching interaction modeling with edge attributes is beneficial for chaotic dynamics prediction. 

The main limitation of the proposed ECGHN framework is that its conservation mechanism is not a hard constraint. Similar to Hamiltonian Neural Networks and Hamiltonian Graph Networks, ECGHN uses Hamiltonian structure as an inductive bias and uses an energy-related training objective to encourage physically consistent trajectories \cite{greydanus2019hamiltonian,sanchez2019hamiltonian}. However, the learned graph Hamiltonian and the energy regularization term do not force every predicted state to lie exactly on a fixed energy level set. In this sense, the method imposes a soft constraint rather than an architecture-level or optimization-level hard constraint \cite{marquez2017imposing}.

As a result, ECGHN can reduce energy error empirically, but it cannot guarantee exact conservation for all initial conditions, unseen graph configurations, integration step sizes, or long rollout horizons. Small approximation errors in the learned Hamiltonian, message-passing functions, or numerical integrator may accumulate over time, which is particularly important for chaotic systems such as the three-body problem and the double pendulum. Future work should therefore study hard-constrained variants of Graph Hamiltonian Networks, for example by using constrained parameterizations, projection steps onto invariant manifolds, symplectic or energy-preserving integrators, or constrained optimization methods that enforce conservation laws by construction rather than only penalizing their violation during training.

\section*{ACKNOWLEDGEMENTS} 

\begin{itemize}
  \item \textbf{Conflicts of Interest:} The authors have no conflicts of interest or competing interests to declare in the context of this paper.
  \item \textbf{Financial and other Support:} R. Zhu gratefully acknowledges the financial support from the Australian Government Research Training Program (RTP).
  \item {\raggedright
    \textbf{Data Sharing:} The datasets analyzed in this study are available at
    \url{https://github.com/greydanus/hamiltonian-nn} and
    \href{https://www.science.org/doi/10.1126/science.1165893}{\nolinkurl{doi:10.1126/science.1165893}}.\par}
  
  \item \textbf{AI Tools:} The paper used AI tools for language polish.
\end{itemize}


\bibliographystyle{apalike}
{\small
\bibliography{example}}
\appendix
\section*{APPENDIX}
\label{sec:appendix}

\subsection*{Transformer Self-Attention as a Fully Connected Graph}
\label{sec:attention_fully_connected_graph}

This subsection formalizes the graph interpretation used in Section~\ref{sec:results}. In an unmasked Transformer self-attention layer, every token, particle, or component can attend to every other token, particle, or component. Thus the layer can be viewed as message passing on a complete directed graph with self-loops. This follows directly from scaled dot-product attention, where the output is computed by applying a softmax to all query--key dot products and then taking a weighted sum of all values \cite{vaswani2017attention}. This viewpoint is also consistent with graph-transformer formulations that describe the original Transformer as operating on fully connected graphs over sequence elements \cite{dwivedi2021generalization}.

Let $H=[\bm{h}_1,\dots,\bm{h}_n]^{\top}\in\mathbb R^{n\times d}$ denote the input node-feature matrix for $n$ elements. For one attention head, define
\[
    Q=HW_Q,\qquad K=HW_K,
    \qquad V=HW_V,
\]
where the $i$th rows are the query $\bm{q}_i$, key $\bm{k}_i$, and value $\bm{v}_i$, respectively. The attention weight from sender node $j$ to receiver node $i$ is
\[
    \alpha_{ij}
    =\frac{\exp\left(\bm{q}_i^{\top}\bm{k}_j/\sqrt{d_k}\right)}
    {\sum_{r=1}^{n}\exp\left(\bm{q}_i^{\top}\bm{k}_r/\sqrt{d_k}\right)}.
\]
The receiver update is therefore
\[
    \bm{z}_i = \sum_{j=1}^{n}\alpha_{ij}\bm{v}_j,
    \qquad i=1,\dots,n.
\]
Equivalently, in matrix form,
\[
    Z=AV,
    \qquad
    A=\operatorname{softmax}\left(\frac{QK^{\top}}{\sqrt{d_k}}\right),
\]
where the softmax is applied row-wise.

Define the directed attention graph as
\[
\begin{gathered}
    G_{\mathrm{att}}=(\mathcal V,\mathcal E_{\mathrm{att}}),
    \qquad
    \mathcal V=\{1,\dots,n\},\\
    \mathcal E_{\mathrm{att}}=\{(j,i):j,i\in\mathcal V\}.
\end{gathered}
\]
For finite query--key scores and no mask, the softmax gives $\alpha_{ij}>0$ for every ordered pair $(j,i)$. Hence every sender $j$ sends a message $\bm{v}_j$ to every receiver $i$, including itself. The adjacency support of the attention layer is therefore
\[
    \operatorname{supp}(A)=\mathbf 1_n\mathbf 1_n^{\top},
\]
which is the adjacency support of a fully connected directed graph with self-loops.

Multi-head attention repeats this complete-graph aggregation in parallel:
\[
\begin{gathered}
    \operatorname{head}_{m,i}=\sum_{j=1}^{n}\alpha^{(m)}_{ij}\bm{v}^{(m)}_j,
    \\
    \operatorname{MHA}_i=\operatorname{Concat}(\operatorname{head}_{1,i},\dots,\operatorname{head}_{M,i})W_O.
\end{gathered}
\]
Thus each head learns a different dense edge-weight matrix on the same complete interaction graph, and the output projection mixes the resulting complete-graph messages. If a mask is introduced, such as a causal decoder mask or padding mask, the masked entries correspond to removed directed edges; the fully connected interpretation applies to unmasked self-attention. This observation connects the HNN-Transformer discussion in Section~\ref{sec:results} to the over-smoothing analysis below: when dense attention maps are repeatedly applied across layers, they behave like global graph-propagation operators that can mix initially distinct node or component features \footnote{A detailed proof and supplementary materials are provided in the Online appendix: \url{https://github.com/zhuruibiao/appendix/blob/main/Appendix.pdf}.}.
\begin{lemma}[Spectral theorem for real symmetric matrices \cite{horn2012matrix}]\label{lem:spectral_theorem_symmetric}
Let $P\in\mathbb R^{n\times n}$ be symmetric. Then all eigenvalues of $P$ are real and there exists an orthonormal eigenbasis $\{\bm{u}_1,\dots,\bm{u}_n\}$ of $\mathbb R^n$ with corresponding eigenvalues $\mu_1,\dots,\mu_n$. Equivalently,
\[
    P = \sum_{j=1}^{n}\mu_j\bm{u}_j\bm{u}_j^{\top}.
\]
Consequently, for every integer $L\geq 0$,
\[
    P^L = \sum_{j=1}^{n}\mu_j^L\bm{u}_j\bm{u}_j^{\top}.
\]
\end{lemma}

\begin{theorem}[Convergence of linearized $L$-layer GCN node features]\label{thm:linearized_gcn_stationary}
Let $S$ be the symmetric normalized propagation matrix defined above, and let
\[
    \bm{v}=\frac{\widehat D^{1/2}\mathbf 1}{\|\widehat D^{1/2}\mathbf 1\|_2}
\]
be the unit eigenvector of $S$ associated with eigenvalue $1$. For any matrix $Y\in\mathbb R^{n\times p}$,
\[
    \lim_{L\to\infty}S^L Y
    = \bm{v}\bm{v}^{\top}Y.
\]
Thus repeated propagation drives node features into the one-dimensional eigenspace associated with eigenvalue $1$.
\end{theorem}

\begin{proof}
Because $G=(V,E)$ is connected and one self-loop is added to every node, the random-walk matrix
\[
    P=\widehat D^{-1}\widehat A
\]
is stochastic, irreducible, and aperiodic. $P$ converges to its unique stationary distribution; equivalently, the eigenvalue $1$ is simple and all other eigenvalues have modulus strictly smaller than $1$.

The matrices $P$ and $S$ are similar because
\[
    S=\widehat D^{1/2}P\widehat D^{-1/2}.
\]
Therefore $S$ has the same eigenvalues as $P$. Moreover, $S\bm{v}=\bm{v}$ for
\[
    \bm{v}=\frac{\widehat D^{1/2}\mathbf 1}{\|\widehat D^{1/2}\mathbf 1\|_2}.
\]
Since $S$ is symmetric, Lemma~\ref{lem:spectral_theorem_symmetric} gives an orthonormal eigenbasis for $S$ and the spectral expansion of its powers. Because the eigenvalue $1$ is simple, we may take $\bm{u}_1=\bm{v}$ and $\lambda_1=1$, so
\[
    S^L = \bm{v}\bm{v}^{\top}+\sum_{j=2}^{n}\lambda_j^L\bm{u}_j\bm{u}_j^{\top},
    \qquad |\lambda_j|<1.
\]
Thus $S^L\to\bm{v}\bm{v}^{\top}$ as $L\to\infty$. Multiplying by any matrix $Y\in\mathbb R^{n\times p}$ gives
\[
    \lim_{L\to\infty}S^L Y=\bm{v}\bm{v}^{\top}Y.
\]
\end{proof}

\end{document}